\documentclass{article}

\usepackage{arxiv}

\usepackage[utf8]{inputenc}
\usepackage[T1]{fontenc}
\usepackage{hyperref}
\usepackage{url}
\usepackage{booktabs}
\usepackage{amsfonts}
\usepackage{nicefrac}
\usepackage{microtype}
\usepackage{graphicx}
\usepackage{natbib}
\usepackage{doi}

\usepackage{longtable}
\usepackage{array}
\usepackage{calc}
\usepackage{amsmath}
\usepackage{amssymb}
\usepackage{wrapfig}
\usepackage{xcolor}
\usepackage{float}
\usepackage{multirow}
\usepackage{capt-of}
\usepackage{algorithm}
\usepackage{algpseudocode}
\usepackage{placeins}
\usepackage[table]{xcolor}

\hypersetup{hidelinks}

\title{\Large Beyond the Calibration Window:\\
Memory-Length-Aware State Pruning for Linear Attention}

\author{Sangheon Lee\thanks{leetkdgjs@capp.snu.ac.kr} \\
	Department of Electrical and \\
    Computer Engineering \\
	Seoul National University\\
	Seoul, Republic of Korea \\
	\And
    Hyuk-Jae Lee \\
	Department of Electrical and \\
    Computer Engineering \\
	Seoul National University\\
	Seoul, Republic of Korea \\
}

\date{}

\renewcommand{\headeright}{}
\renewcommand{\undertitle}{}
\renewcommand{\shorttitle}{Beyond the Calibration Window: Memory-Length-Aware State Pruning for Linear Attention}

\hypersetup{
pdftitle={Beyond the Calibration Window},
pdfauthor={Sangheon Lee, Hyuk-Jae Lee},
pdfkeywords={Linear attention, State compression, Structured pruning},
}

\begin{document}
\maketitle

\begin{abstract}
In linear attention, pruning channels from recurrent states
reduces memory and decoding costs, but uniform pruning
can severely degrade retrieval performance.
We show that per-head capacity allocation substantially affects pruning
quality and identify a limitation of Fisher importance estimates for
the allocation: when measured within a finite calibration window,
they underestimate the relative
importance of heads whose memory lengths are long compared with the window.
This \emph{calibration-window bias} appears in retrieval performance
but is largely hidden in perplexity and zero-shot accuracy.
We propose Corrected Fisher, a training-free state pruning method
that corrects this bias using per-head memory lengths
and the calibration-window length.
A truncation model estimates the fraction of temporal contributions
observed within the window, allowing importance to be corrected
across heads while preserving intra-head channel rankings.
On Gated DeltaNet 1.3B, Corrected Fisher uses only 2K-token calibration
to achieve retrieval performance comparable to Fisher-based pruning
with a 32K-token window and outperforms DRRQR with recovery fine-tuning
on retrieval.
At a 30\% keep ratio, our method achieves a $2.03\times$ end-to-end decoding speedup over the dense model on an A100 GPU at a batch size of 256.
The correction also improves retrieval performance on the hybrid model
Qwen3.5-2B, and an adapted correction reduces a similar
calibration-window bias in recurrent-state quantization.
\end{abstract}


\section{Introduction}
\label{sec:intro}

Linear attention stores information from past tokens
in a fixed-size recurrent state, so the state needed for decoding does not grow
with the sequence length \citep{katharopoulos2020transformers, yang2025gated}.
However, each sequence maintains its own state,
which must be read and updated at each decoding step.
Thus, as batch size grows, the storage and memory access costs of these states increase accordingly.
Structured pruning removes channels along the shared query--key
dimension, directly reducing recurrent-state size
and these costs~\citep{nazari2026key}.

A prior channel pruning method, DRRQR~\citep{nazari2026key},
selects channels within each head using rank-revealing QR (RRQR)
while assigning the same capacity to every head.
However, in decay-based linear attention models,
heads differ in both how long they retain information
and how much they contribute to predictions.
In Gated DeltaNet (GDN) 1.3B~\citep{yang2025gated},
memory lengths estimated from decay range from approximately
one token to over 7,000 tokens across heads.
How capacity is allocated across these heads under the same total budget therefore matters for pruning.
Indeed, changing only the allocation across heads while retaining
DRRQR's channel selection method increases average retrieval accuracy
from 20.1 to 29.4 at a 30\% keep ratio (Section~\ref{sec:analysis}).
This shows that state pruning must consider both which channels
to retain and how much capacity to allocate to each head.

Such non-uniform pruning requires an appropriate importance criterion for per-head allocation.
Local errors based on RRQR energy~\citep{nazari2026key}
and state energy capture reconstruction errors in activations and states,
respectively, but do not directly account for how long
the effects of these errors persist.
In our experiments, allocating per-head capacity using RRQR energy alone fails to adequately protect long-memory heads and yields even lower retrieval performance than uniform pruning.
Addressing this requires accounting for the temporal effects of errors,
for which we consider two approaches.
One is to weight local error by memory length,
as in recurrent-state quantization \citep{stepquant, zhang2026damp}.
This captures error persistence but does not directly reflect
sensitivity to the final prediction loss.
Consistent with this, our baseline that weights state energy by memory length
shows substantial degradation in perplexity and zero-shot accuracy.
The other approach measures the importance of each channel using gradients
of the prediction loss computed on calibration data.
We apply mask-based Fisher importance~\citep{kwon2022fast}
to the shared query--key channels of linear attention
and use it for both channel selection and per-head capacity allocation.

Although Fisher importance is effective for pruning
Transformers~\citep{kwon2022fast}, we find that its estimates
in decay-based linear attention models are biased
by the length of the calibration window.
Specifically, gradients computed on a finite calibration sequence
reflect only effects on losses within that sequence
and cannot capture those extending beyond its end.
Consequently, the relative importance of heads whose memory lengths
are long compared with the calibration window is underestimated;
we call this \emph{calibration-window bias}.
We observe this bias in our experiments: extending the calibration
window from 1K to 32K tokens on the same documents shifts capacity
toward long-memory heads and improves retrieval performance
(Section~\ref{sec:window}).
In contrast, perplexity and zero-shot accuracy remain nearly unchanged,
making this bias difficult to detect from these metrics alone.

To address this bias, we propose an importance correction based on
per-head memory lengths and the calibration-window length.
Using a truncation model that approximates how state perturbations
decay over time, we estimate the fraction of the total temporal
contribution observed within the window and correct Fisher importance
by its inverse.
Since Fisher importance already includes contributions observed within
the window, multiplying it directly by memory length
places excessive weight on long-memory heads.
Our correction instead compensates only for contributions truncated
beyond the window, and its magnitude depends on memory length
relative to the window length.
Under this model, memory-length weighting of local error
can be interpreted as an approximate correction for a one-token window.
The same correction factor is applied to all channels within a head,
so it preserves intra-head channel rankings
while adjusting relative importance across heads.
Our method, Corrected Fisher, uses this corrected importance estimate
to allocate the total channel budget across heads
without additional training.

On GDN, Corrected Fisher achieves retrieval performance comparable
to Fisher-based allocation with a 32K-token calibration window
using only a 2K-token window.
Without additional training, it outperforms DRRQR with recovery
fine-tuning on retrieval at all budgets, and at a 50\% keep ratio,
it performs better across all metrics, including perplexity
and zero-shot accuracy.
Window correction also improves retrieval performance on the hybrid
model Qwen3.5-2B-Base~\citep{qwen} (Section~\ref{sec:hybrid}).
We implement a decode kernel that supports different head capacities,
translating the reduced state size into a $2.03\times$ end-to-end
decoding speedup over the dense GDN model on an A100 GPU
at a 30\% keep ratio and a batch size of 256.
Finally, we observe the same calibration-window bias in
GGA~\citep{huang2026lowbit}, a gradient-based state quantization method,
and demonstrate the benefits of window correction.

Our contributions are as follows:
\begin{itemize}
  \item We show that per-head capacity allocation is key to addressing
  the performance degradation in uniform channel pruning
  of linear attention states.
  To identify effective criteria for this allocation, we compare
  reconstruction-based local error, memory-length weighting,
  and Fisher importance.

  \item We identify calibration-window bias in Fisher importance
  measured within finite calibration windows and derive
  window-corrected importance from a truncation model,
  which also interprets memory-length weighting of local error
  as a correction for a one-token window.
  We further show that the same bias arises in recurrent-state quantization.

  \item Using only 2K-token calibration, our state pruning method
  achieves retrieval performance comparable to Fisher-based pruning
  with 32K-token calibration, without additional training.
  We implement a decode kernel that supports non-uniform head capacities
  and translates reduced state size into end-to-end decoding speedups.
\end{itemize}

\section{Background and Related Work}
\label{sec:background}

\subsection{Background}
\label{sec:bg}

\paragraph{Linear attention states.}
A linear attention head summarizes past information in a recurrent state
$H_t \in \mathbb{R}^{d_k \times d_v}$ whose size is independent of
the sequence length.
At token $t$, the transition $A_t$ acts on the previous state, the outer product $k_t v_t^{\top}$ of a key $k_t \in \mathbb{R}^{d_k}$ and a value $v_t \in \mathbb{R}^{d_v}$ is added, and a query $q_t \in \mathbb{R}^{d_k}$ then reads from the updated state:
\begin{equation}
  H_t = A_t H_{t-1} + k_t v_t^{\top}, \qquad
  o_t^{\top} = q_t^{\top} H_t.
  \label{eq:la}
\end{equation}
Decay-based models use a scalar \citep{sun2023retentive, dao2024transformers} or diagonal decay \citep{yang2024gated, qin2024hgrn2} as $A_t$, and GDN \citep{yang2025gated} uses $A_t = \alpha_t (I - \beta_t k_t k_t^{\top})$ (with $\beta_t$ also absorbed into $v_t$), which combines a scalar decay $\alpha_t \in (0, 1)$ with a delta-rule correction along the incoming key.
The shared query--key dimension $d_k$ indexes the rows of $H_t$, so reducing this dimension proportionally reduces recurrent-state storage when $d_v$ is fixed.

\paragraph{Channel pruning.}
Channel pruning retains a subset of the $d_k$ shared query--key channels
and restricts state updates to these channels, reducing the corresponding
dimension of the recurrent state.
For each head, DRRQR \citep{nazari2026key} stacks key and query activations
from calibration data into a matrix and selects channels via
strong rank-revealing QR (RRQR) \citep{gu1996efficient}.
It uses uniform pruning, which retains the same number of channels in every head, and recovers performance after pruning through LoRA-based \citep{hu2022lora} recovery fine-tuning (RFT) with knowledge distillation from the original model.
The authors also compare DRRQR with existing pruning criteria, including
gradient-based sensitivity, all under uniform pruning.
Thus, these methods fix the number of retained channels per head
and determine only which channels to retain.

\subsection{Related work}
\label{sec:related}

\paragraph{Importance-based structured pruning.}
Structured pruning methods for Transformers often use loss gradients
to assess the importance of model components.
\citet{michel2019sixteen} introduce a mask variable for each attention head
and measure its importance using the gradient of the loss with respect
to that mask.
\citet{kwon2022fast} measure the importance of attention heads and FFN
filters using Fisher information with respect to their masks, and propose
a post-training pruning framework that determines which heads and filters
to retain across the model without retraining.
These studies do not examine how calibration-window length affects
importance estimates. This dependence is particularly important in
linear attention models, where decay induces different memory
timescales across heads. We apply mask-based Fisher importance to
the shared query--key channels of linear attention, and correct for
its dependence on calibration-window length.

\paragraph{State compression in linear attention.}
Two approaches have been studied for reducing the recurrent state of linear attention: pruning, which removes channels or heads, and quantization, which lowers the precision used to store the state.
In both approaches, state errors introduced at one step propagate
through subsequent state updates, so their temporal effects must be
considered alongside their magnitudes.
For pruning, DRRQR~\citep{nazari2026key} reduces states at the channel level,
whereas \citet{sun2026state} propose head-level pruning based on the observation that linear attention heads form two groups according to the effective rank of their states.
DASC~\citep{yu2026dasc} derives retention horizons for heads or channels
from model weights and retains only those with long horizons
in state checkpoints stored for prefix reuse.

For quantization, STEPQuant~\citep{stepquant} allocates precision
based on error magnitude and memory lifetime,
while DAMP~\citep{zhang2026damp} combines quantization error
with decay-induced error persistence to select key channels
to retain in FP16.
GGA~\citep{huang2026lowbit} weights quantization residuals
by gradient sensitivity to subsequent prediction loss
and allocates bit widths across heads under a model-wide storage budget.
Other studies explore low-precision storage of recurrent states
or low-precision computation of linear recurrences
\citep{pan2026leapquant, tumma2026linquant}.
Among these methods, DASC, STEPQuant, and DAMP use decay
to estimate how long information or errors persist;
our local error baselines follow the same principle.
In contrast, we study the bias in relative importance across heads
that arises when gradient-based importance is measured
within a finite calibration window.
Section~\ref{sec:discussion} shows that the same bias also occurs
in GGA and that our window correction, adapted to the GGA cost, reduces this bias.

\section{Memory-Length-Aware Capacity Allocation}
\label{sec:method}

\subsection{Problem formulation}
\label{sec:formulation}

Let $\mathcal{H}$ denote the set of all heads across all layers.
For each head $h \in \mathcal{H}$, we retain a fixed set of channels
$\mathcal{K}_h \subseteq \{1,\dots,d_k\}$ along the shared query--key
dimension, with $d_h = |\mathcal{K}_h|$.
The same channels are retained in the query and key vectors,
with the state update restricted to the retained channels.
The pruned head therefore maintains a logical recurrent state of size
$d_h \times d_v$~\citep{nazari2026key}.

Given a target keep ratio $\rho$, we impose a total budget
$B \approx \rho\, d_k |\mathcal{H}|$.
Our goal is to choose the retained channels across heads to minimize
degradation in model quality:
\begin{equation}
  \min_{\{d_h, \mathcal{K}_h\}_{h \in \mathcal{H}}}
  \mathcal{D}\bigl(\{\mathcal{K}_h\}_{h \in \mathcal{H}}\bigr)
  \quad \text{subject to} \quad
  \sum_{h \in \mathcal{H}} d_h = B, \quad
  m \le d_h \le d_k,
  \label{eq:budget}
\end{equation}
where $\mathcal{D}$ denotes the degradation in model quality relative to the dense model, including language modeling and retrieval performance, and $m$ is the minimum number of retained channels per head.
We call $d_h$ the \emph{capacity} of head $h$,
the choice of $\{d_h\}_{h \in \mathcal{H}}$ the \emph{allocation},
and the choice of $\mathcal{K}_h$ given $d_h$ the \emph{selection}.
Uniform pruning, including DRRQR~\citep{nazari2026key},
fixes $d_h \approx B/|\mathcal{H}|$ and optimizes only the selection.
Building on the observation that per-head allocation substantially affects
model quality, particularly retrieval performance
(Section~\ref{sec:analysis}), we jointly optimize the allocation and selection.

\subsection{Memory length and pruning criteria}
\label{sec:scores}

\paragraph{Memory length.}
For heads with scalar decay $\alpha_{h,t} \in (0, 1)$, such as those in GDN, we estimate a memory length from the average log decay over $N$ calibration sequences of $W$ tokens each:
\begin{equation}
  \bar{\alpha}_h
  = \exp\Bigl( \frac{1}{NW} \sum_n \sum_{t=1}^{W} \log \alpha_{h,t}^{(n)} \Bigr),
  \qquad
  \tau_h = \frac{1}{1 - \bar{\alpha}_h},
  \label{eq:memory_length}
\end{equation}
where $\alpha_{h,t}^{(n)}$ is the decay of head $h$ at token $t$ of sequence $n$.
The effective decay factor $\bar{\alpha}_h$ is the geometric mean of the
observed decay factors, and $\tau_h = \sum_{\ell=0}^{\infty} \bar{\alpha}_h^{\ell}$
measures cumulative retention under this effective decay.
We use $\tau_h$ as a decay-based proxy for memory length,
which varies widely across heads: some forget information rapidly,
while others retain it much longer.

\paragraph{Weighting local error by memory length.}
We refer to the reconstruction error introduced by channel removal
in the activations or state at each step as local error.
Local error measures the error magnitude at a given step but does not
directly account for how long its effects persist.
An error introduced at one step remains in the state and affects
subsequent steps, with its cumulative effect approximately proportional
to $\tau_h$.
Thus, errors of the same magnitude have a larger cumulative effect
in heads with longer memory lengths.
Prior work on recurrent-state quantization accounts for this temporal
effect by weighting local error according to memory length~\citep{stepquant, zhang2026damp}.

We adopt this weighting as a baseline for capacity allocation.
For each local error measure, we estimate the cost $E_h(d)$ of retaining $d$ channels in head $h$.
We multiply this cost by $\tau_h$ from Eq.~\eqref{eq:memory_length} and minimize the total weighted cost under the budget constraints in Eq.~\eqref{eq:budget}:
\begin{equation}
  \min_{\{d_h\}_{h\in\mathcal{H}}}
  \sum_{h\in\mathcal{H}} \tau_h E_h(d_h).
  \label{eq:local_allocation}
\end{equation}
Specifically, we use two local error measures: the fraction of query--key activation energy not represented by the channels selected by RRQR (RRQR energy)~\citep{nazari2026key}, and the fraction of state energy associated with the pruned channels (state energy).

\paragraph{Fisher importance.}
Weighting local errors by $\tau_h$ approximates the long-term propagation of errors introduced at each step, but still does not capture how channel removal affects predictions.
To account for how much each channel contributes to predictions, we score shared query--key channels of linear attention using mask-based Fisher importance~\citep{kwon2022fast}.
Whereas the gradient-sensitivity scores of \citet{nazari2026key} are used for channel selection under uniform pruning, we use Fisher importance to guide both channel selection and capacity allocation across heads.
We place a mask $z_{h,j}$ on each channel $j$ of head $h$.
For head $h$, let $\tilde{q}_t$ and $\tilde{k}_t$ denote the query and key activations to which these masks are applied.
These activations may differ from the recurrence inputs $q_t$
and $k_t$ due to model-specific preprocessing such as normalization.
The mask $z_{h,j}$ multiplies both $\tilde{q}_{t,j}$ and
$\tilde{k}_{t,j}$.

For a calibration sequence $n$ of $W$ tokens, let $\mathcal{L}^{(n)}(z)$
denote the mean next-token prediction loss over its positions.
The loss gradient with respect to the shared channel mask is
\begin{equation}
  g_{h,j}^{(n)}
  = \left.\frac{\partial \mathcal{L}^{(n)}(z)}{\partial z_{h,j}}\right|_{z=\mathbf{1}}
  = \sum_{t=1}^{W} \left(
      \frac{\partial \mathcal{L}^{(n)}}{\partial \tilde{q}_{t,j}}\,\tilde{q}_{t,j}
    + \frac{\partial \mathcal{L}^{(n)}}{\partial \tilde{k}_{t,j}}\,\tilde{k}_{t,j}
    \right),
  \label{eq:maskgrad}
\end{equation}
where all activations and gradients are evaluated on the dense model.
We define the Fisher importance of channel $j$ in head $h$, measured with window $W$, as
\begin{equation}
  F_{h,j}(W) = \sum_n \bigl(g_{h,j}^{(n)}\bigr)^2.
  \label{eq:fisher}
\end{equation}
Computing $F_{h,j}(W)$ requires one forward and backward pass per calibration sequence.

\subsection{Calibration-window correction}
\label{sec:window_correction}

\paragraph{Calibration-window bias.}
Fisher importance (Eq.~\eqref{eq:fisher}) is measured using losses
at only the $W$ positions within each calibration sequence.
The effects of channel removal on predictions beyond the calibration window are therefore not reflected in $F_{h,j}(W)$.
The extent of this truncation depends on the head's memory length
relative to $W$.
For heads with $\tau_h \ll W$, the effects of channel removal
decay rapidly, so the calibration window captures most of
their temporal contribution.
For heads with $\tau_h$ comparable to or larger than $W$,
a substantial portion of these effects is truncated at the end
of the window.
Consequently, $F_{h,j}(W)$ measured within a finite calibration window
systematically underestimates the relative importance of these long-memory heads.
We refer to this as \emph{calibration-window bias}.
To correct this bias, we use the head's memory length and the window
length to approximate the fraction of the total temporal contribution
observed within the window, and derive a correction factor from this fraction.

\paragraph{Truncation model.}
We derive the correction factor under two assumptions.
First, the effect of information written to the state at position $t$ on the prediction $\Delta$ steps later decays as $\bar{\alpha}_h^{\Delta} \approx e^{-\Delta/\tau_h}$.
This approximation follows from $\bar{\alpha}_h = 1 - 1/\tau_h$ in Eq.~\eqref{eq:memory_length} and holds when the decay is slow.
Second, we decompose $g^{(n)}_{h,j}$ in Eq.~\eqref{eq:maskgrad}
into contributions from pairs of a masking position $t$
and a loss position $t' = t + \Delta \ge t$.
We then assume that cross terms between contributions from different pairs
are negligible on average and that, after factoring out decay,
the second moments of these contributions are constant across positions.
Under these assumptions, $F_{h,j}(W)$ accumulates squared contributions,
which decay as $e^{-2\Delta/\tau_h}$.
Because the effect of information written at position $t$ is observed at only $W - t$ positions within the window, the observed fraction of its accumulated contribution is $1 - e^{-2(W-t)/\tau_h}$.
Averaging this fraction over the window using a continuous approximation
gives
\begin{equation}
  \begin{aligned}
    f_h(W)
    &=
    \frac{1}{W}\int_0^W
    \left(1-e^{-2(W-t)/\tau_h}\right)\,dt \\
    &=
    1-\frac{\tau_h}{2W}
    \left(1-e^{-2W/\tau_h}\right).
  \end{aligned}
  \label{eq:observed-fraction}
\end{equation}

\paragraph{Window-corrected importance.}
We define the general correction
\begin{equation}
  c(\lambda, W)
  =
  \left[
    1-\frac{\lambda}{W}\left(1-e^{-W/\lambda}\right)
  \right]^{-1},
  \label{eq:window_correction}
\end{equation}
so that the correction factor is $c(\tau_h/2, W) = 1/f_h(W)$.
Under the truncation model, we correct the bias in relative importance
across heads caused by window truncation using
$c(\tau_h/2, W)\,F_{h,j}(W)$.

In contrast, the memory length $\tau_h$ is estimated from the average per-step
log decay observed during calibration, as defined in
Eq.~\eqref{eq:memory_length}.
Since this estimate does not accumulate contributions from future losses,
we do not apply the correction for temporal truncation to $\tau_h$ and
use the value estimated from the same calibration sequences
as the Fisher importance.

The correction factor is shared by all channels within each head,
so it preserves the intra-head Fisher importance ranking while adjusting
relative importance across heads.
We therefore retain the $d_h$ channels with the highest Fisher importance
in each head and use the corrected importance only for the capacity allocation.
Let $R_h(d)$ denote the total Fisher importance of the channels removed
when head $h$ retains its top $d$ channels.
Our method, which we call Corrected Fisher, solves the following
allocation problem under the budget constraints in Eq.~\eqref{eq:budget}:
\begin{equation}
  \min_{\{d_h\}_{h\in\mathcal{H}}}
  \sum_{h\in\mathcal{H}} c(\tau_h/2, W)\,R_h(d_h).
  \label{eq:corrected_allocation}
\end{equation}

\paragraph{Interpretation.}

The correction factor has a clear interpretation in two limiting regimes.
When $\tau_h \ll W$, $c(\tau_h/2, W) \approx 1$, leaving the Fisher
importance of short-memory heads nearly unchanged.
When $\tau_h \gg W$, $c(\tau_h/2, W) \approx \tau_h/W$,
so the importance of long-memory heads is scaled in proportion
to $\tau_h/W$.
Thus, the magnitude of the correction is determined by memory length
relative to the window length, rather than by memory length alone.

This truncation model also provides a theoretical interpretation
of memory-length weighting for local error.
Treating a single-step observation as $W=1$ in the continuous
approximation gives $c(\tau_h/2, 1) \approx \tau_h$ when $\tau_h \gg 1$.
The $\tau_h$ weighting in Eq.~\eqref{eq:local_allocation} can therefore
be interpreted as a correction that converts local error measured
at a single step into an estimate of its cumulative effect over time.
Fisher importance, in contrast, already includes contributions within
a window of $W$ steps, so multiplying it directly by $\tau_h$
places excessive weight on long-memory heads.

\subsection{Blockwise capacity allocation}
\label{sec:allocation}

Eqs.~\eqref{eq:local_allocation} and~\eqref{eq:corrected_allocation}
both minimize a weighted sum of per-head costs,
$\sum_h w_h C_h(d_h)$, under the budget constraints
in Eq.~\eqref{eq:budget}.
The local error baselines use $(w_h,C_h)=(\tau_h,E_h)$,
Corrected Fisher uses $(c(\tau_h/2,W),R_h)$,
and Fisher uses $(1,R_h)$.
The Fisher-based cost $R_h$ sums the sensitivities of individual
channels measured in the dense model and does not explicitly account
for interactions when multiple channels are removed simultaneously.
It can therefore underestimate the degradation in model quality
when most channels of a head are removed together.
To mitigate this, we impose a minimum capacity $m$ on each head
and apply the same lower bound to the local error baselines
for a fair comparison.

We solve the weighted-cost minimization problem by allocating capacity in blocks of channels.
Within each head, we sort channels according to the order given by each
criterion (e.g., descending Fisher importance for Fisher-based methods)
and group $s$ consecutive channels into blocks
to support efficient GPU computation and reduce the allocation search space.
The score of block $b$ in head $h$ is defined as the reduction in
weighted cost obtained by adding that block while retaining the
first $b-1$ blocks:
\begin{equation}
  \phi_{h,b}
  = w_h\bigl[C_h((b-1)s)-C_h(bs)\bigr].
  \label{eq:block_score}
\end{equation}
For Corrected Fisher, this score is the sum of Fisher importance
over the channels in the block, multiplied by the correction factor
$c(\tau_h/2,W)$.

When block scores are non-increasing within each head,
we first retain the initial $m/s$ blocks in every head
to satisfy the minimum capacity $m$.
We then add the remaining blocks across all heads in descending
order of score until the total capacity reaches $B$.
In this case, the procedure minimizes the weighted cost
among blockwise allocations and jointly determines
each head's capacity $d_h$ and retained channel set $\mathcal{K}_h$.
Because this allocation follows a global ranking, increasing the budget
under the same block ranking and minimum capacity only adds blocks,
so all channels retained under a smaller budget
are also retained under a larger budget.
When block scores are not guaranteed to be non-increasing,
as with RRQR energy, we instead use dynamic programming
to minimize the weighted cost.

\section{Experiments}
\label{sec:experiments}

\subsection{Experimental setup}
\label{sec:setup}

\paragraph{Model and pruning.}

We evaluate our method on GDN 1.3B \citep{yang2025gated}\footnote{
\url{https://huggingface.co/m-a-p/1.3B-100B-GatedDeltaNet-pure}}.
The model has 24 layers with 8 heads each ($|\mathcal{H}|=192$),
and all heads have $d_k=d_v=256$.
We prune the shared query--key channels at keep ratios
$\rho=30\%,40\%$, and $50\%$.
Head capacities are allocated in blocks of $s = 16$ channels, and all non-uniform allocation methods use the same minimum capacity $m = 32$.

\paragraph{Calibration.}

Unless otherwise specified, we use a calibration window of
$W=2{,}048$ (2K) tokens.
For calibration, we select $N=128$ documents containing at least 2,048 tokens from FineWeb-Edu~\citep{penedo2024fineweb}
and use the first 2,048 tokens of each document,
with one document per calibration sequence.
Fisher importance, memory length, and state energy are all measured
on this calibration data.

\paragraph{Compared methods.}

We use DRRQR \citep{nazari2026key} as the uniform pruning baseline, with its official implementation \citep{nazari2026drrqrcode} for calibration, RRQR selection, and the recovery fine-tuning in DRRQR + RFT.
For non-uniform allocation, we compare
State energy $\times\,\tau$, which weights state energy by memory length;
Fisher, which uses uncorrected Fisher importance;
and our proposed Corrected Fisher.
We analyze the effects of allocation and selection separately
and compare additional allocation criteria
in Section~\ref{sec:analysis}.
All methods except DRRQR + RFT are training-free.

\paragraph{Retrieval evaluation.}

Following \citet{arora2024just}, we evaluate retrieval
performance on six recall-intensive tasks:
FDA~\citep{arora2023language},
SWDE~\citep{hao2011forest,lockard2019openceres},
SQuAD~\citep{rajpurkar2018know},
TriviaQA~\citep{joshi2017triviaqa},
Natural Questions (NQ)~\citep{kwiatkowski2019natural},
and DROP~\citep{dua2019drop}.
Throughout the paper, the average retrieval accuracy and
\textit{Avg.} in the tables refer to the mean across these six tasks.
We also evaluate RULER~\citep{hsieh2024ruler} with a 2K-token context length and report the average score as RULER$_{2\mathrm{K}}$.

\paragraph{General language evaluation.}

We evaluate language modeling using word perplexity on
WikiText-2~\citep{merity2016pointer}, denoted PPL$_{2\mathrm{K}}$ and PPL$_{10\mathrm{K}}$ for context lengths of 2K and 10K tokens, respectively.
We evaluate zero-shot performance on seven tasks:
LAMBADA~\citep{paperno2016lambada},
PIQA~\citep{bisk2020piqa},
HellaSwag~\citep{zellers2019hellaswag},
WinoGrande~\citep{sakaguchi2020winogrande},
ARC-Easy and ARC-Challenge~\citep{clark2018think},
and BoolQ~\citep{clark2019boolq},
and report their average as 0-shot in the tables.
We use normalized accuracy for HellaSwag and ARC-Challenge
and accuracy for the remaining tasks.

\paragraph{Efficiency measurement.}

We measure decoding speed over 256 decoding steps on
NVIDIA RTX A5000 (24\,GB) and A100 (80\,GB) GPUs
using 1,024-token prompts and CUDA graphs.
Speedup is the ratio of end-to-end decoding throughput
to that of the dense model on the same GPU at the same batch size.

\subsection{Main results}
\label{sec:main}

\begin{table}[t]
\centering

\caption{
Main results on GDN 1.3B at different target keep ratios $\rho$.
Rows below the separating line are references: Fisher ($W = $ 32K) uses a
longer calibration window, and DRRQR + RFT applies the recovery fine-tuning of
\citet{nazari2026key} after pruning; all other rows are training-free.
Bold marks the best result above the separating line for each retrieval metric.
}
\label{tab:main}

\normalsize
\setlength{\tabcolsep}{4pt}
\begin{tabular}{llccccccc}
\toprule
& & \multicolumn{4}{c}{Retrieval tasks $\uparrow$} & \multicolumn{3}{c}{General language tasks} \\
\cmidrule(lr){3-6}\cmidrule(lr){7-9}
$\rho$ & Method & FDA & SWDE & Avg. & RULER$_{2\mathrm{K}}$ & PPL$_{2\mathrm{K}}\downarrow$ & PPL$_{10\mathrm{K}}\downarrow$ & 0-shot$\uparrow$ \\
\midrule
-- & Dense & 39.78 & 33.46 & 37.54 & 47.10 & 16.83 & 15.56 & 60.32 \\
\midrule
\multirow{6}{*}{30\%}
& DRRQR                       & 8.99 & 9.28 & 20.06 & 14.30 & 20.53 & 19.59 & 55.09 \\
& State energy $\times\,\tau$ & 27.52 & 30.27 & 33.04 & 30.34 & 24.11 & 22.84 & 53.35 \\
& Fisher                      & 22.52 & 28.40 & 33.80 & 36.67 & 18.88 & 17.61 & 58.35 \\
& Corrected Fisher (ours)     & \textbf{36.24} & \textbf{37.30} & \textbf{38.88} & \textbf{40.75} & 18.95 & 17.54 & 58.01 \\
\arrayrulecolor{black!40}\cmidrule(lr){2-9}\arrayrulecolor{black}
& DRRQR + RFT                 & 13.26 & 15.18 & 26.44 & 29.64 & 18.27 & 17.28 & 58.29 \\
& Fisher ($W{=}$32K)          & 39.24 & 35.24 & 38.86 & 38.90 & 18.88 & 17.45 & 57.75 \\
\midrule
\multirow{6}{*}{40\%}
& DRRQR                       & 13.90 & 16.68 & 24.90 & 23.58 & 18.70 & 17.67 & 56.84 \\
& State energy $\times\,\tau$ & 26.70 & 28.30 & 33.46 & 33.72 & 20.65 & 19.21 & 56.60 \\
& Fisher                      & 36.15 & 35.71 & 37.76 & 43.21 & 17.93 & 16.61 & 59.24 \\
& Corrected Fisher (ours)     & \textbf{39.87} & \textbf{35.90} & \textbf{38.86} & \textbf{43.93} & 17.92 & 16.56 & 59.19 \\
\arrayrulecolor{black!40}\cmidrule(lr){2-9}\arrayrulecolor{black}
& DRRQR + RFT                 & 17.53 & 18.56 & 28.76 & 34.55 & 17.73 & 16.65 & 58.90 \\
& Fisher ($W{=}$32K)          & 40.15 & 35.90 & 38.91 & 45.19 & 17.86 & 16.47 & 58.94 \\
\midrule
\multirow{6}{*}{50\%}
& DRRQR                       & 20.07 & 19.31 & 27.20 & 29.51 & 18.11 & 17.05 & 57.46 \\
& State energy $\times\,\tau$ & 30.97 & 30.93 & 35.98 & 38.48 & 19.36 & 17.98 & 58.22 \\
& Fisher                      & 38.60 & \textbf{36.55} & 37.83 & \textbf{45.74} & 17.47 & 16.15 & 59.80 \\
& Corrected Fisher (ours)     & \textbf{39.60} & 36.18 & \textbf{38.25} & 45.30 & 17.46 & 16.12 & 59.67 \\
\arrayrulecolor{black!40}\cmidrule(lr){2-9}\arrayrulecolor{black}
& DRRQR + RFT                 & 22.43 & 21.37 & 30.31 & 39.81 & 17.47 & 16.34 & 59.39 \\
& Fisher ($W{=}$32K)          & 39.96 & 35.61 & 38.14 & 45.92 & 17.39 & 16.04 & 59.75 \\
\bottomrule
\end{tabular}
\end{table}

Table~\ref{tab:main} compares pruning performance on GDN 1.3B
at keep ratios $\rho = 30\%$, $40\%$, and $50\%$.
Our primary comparison includes training-free methods using
2K-token calibration, with DRRQR + RFT and Fisher using
32K-token calibration as references.
For Fisher ($W=32\mathrm{K}$), we use the first 32,768 tokens
of a different set of 128 documents containing at least 32,768 tokens.

\paragraph{Limitations of uniform allocation.}
DRRQR, which assigns the same capacity to every head,
substantially degrades retrieval performance.
The drops are particularly pronounced on FDA, SWDE, and RULER:
at a 30\% keep ratio, their scores fall to 8.99, 9.28, and 14.30,
respectively, far below the dense model's 39.78, 33.46, and 47.10.
Even after the RFT proposed with DRRQR \citep{nazari2026key}, these scores recover only to 13.26, 15.18, and 29.64.
In contrast, the non-uniform allocation methods outperform
DRRQR + RFT on most retrieval metrics without additional training;
the only exceptions are the RULER scores of State energy $\times\,\tau$
at keep ratios of 40\% and 50\%.
Section~\ref{sec:analysis} shows that most of this improvement
comes from allocation rather than channel selection.

\paragraph{Choice of allocation criterion.}
State energy $\times\,\tau$, which weights local error by memory length,
outperforms DRRQR on retrieval at every budget
(e.g., average retrieval accuracy of 33.04 versus 20.06
at a 30\% keep ratio).
However, its performance on general language tasks degrades substantially:
at 30\%, perplexity reaches 24.11 and zero-shot accuracy falls to 53.35.
Fisher-based allocation achieves higher average retrieval accuracy
and RULER scores than State energy $\times\,\tau$ at all three budgets,
while also performing better on general language tasks.
Thus, Fisher importance, which directly accounts for the effects
on predictions, provides a better allocation criterion
than memory-length-weighted local error.

\paragraph{Dependence on the calibration window.}
The retrieval performance of Fisher-based allocation depends strongly
on the calibration window.
Measuring Fisher importance with a 32K-token window instead of the 2K window
increases FDA accuracy from 22.52 to 39.24 and average retrieval accuracy
from 33.80 to 38.86 at a 30\% keep ratio,
with larger gains at smaller budgets.
In contrast, perplexity at 30\% is 18.88 for both windows,
and zero-shot accuracy differs by at most 0.6 points
across the three budgets.
These results are consistent with calibration-window bias,
whose effects appear primarily in retrieval performance.
We examine this bias in more detail in Section~\ref{sec:window}.

\paragraph{Effect of window correction.}
Our method closes most of the gap caused by calibration-window bias
while retaining the 2K-token calibration window.
Compared with Fisher, it improves the average retrieval accuracy
by 5.08, 1.10, and 0.42 points at keep ratios of 30\%, 40\%, and 50\%,
respectively, and differs from Fisher with a 32K-token window
by at most 0.11 points at all three budgets.

\paragraph{General language tasks.}
Window correction leaves performance on general language tasks
nearly unchanged.
Across all three budgets, the differences between Corrected Fisher and Fisher are at most 0.07 in perplexity and 0.4 points in zero-shot accuracy.
Moreover, performance on general language tasks does not reliably
reflect retrieval performance.
At a 30\% keep ratio, DRRQR + RFT achieves better perplexity (18.27)
and zero-shot accuracy (58.29) than our method (18.95 and 58.01),
but its average retrieval accuracy is 26.44,
more than 12 points below our method's 38.88.
Evaluating only perplexity or zero-shot accuracy
would therefore miss these differences in retrieval performance.

\subsection{Calibration-window bias and correction}
\label{sec:window}

\begin{figure*}[b]
\centering

\includegraphics[width=.92\linewidth]{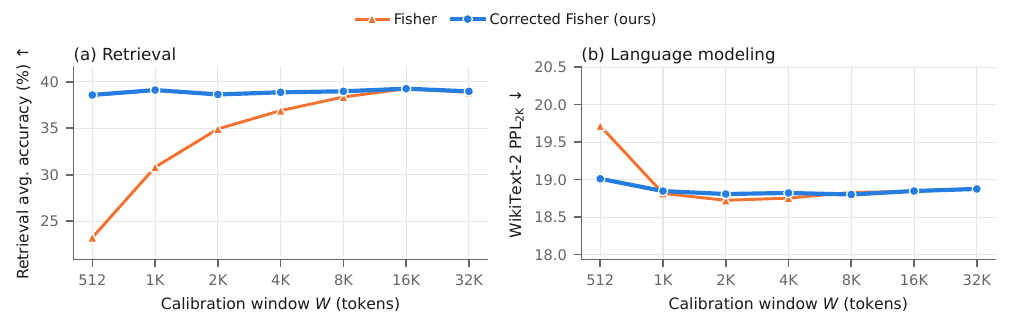}

\caption{
Calibration-window bias and correction at $\rho = 30\%$.
Both methods use $W$-token prefixes of the 128 documents in the 32K calibration set.
(a) Average accuracy over the six retrieval tasks. (b) WikiText-2 perplexity with a 2K-token evaluation context.
}
\label{fig:window}

\label{fig:window_sweep}
\end{figure*}

To examine how calibration-window bias varies with window length $W$,
we fix the calibration document set and vary $W$.
We use the first $W$ tokens of each of the 128 documents
in the 32K calibration set, with $W$ ranging from 512 to 32K.
All experiments use $\rho = 30\%$, and for the Fisher importance measured with each window, we compare performance and allocation with and without the correction.

\paragraph{Bias across window lengths.}
In Figure~\ref{fig:window}(a), Fisher achieves an average retrieval
accuracy of only 23.26 at $W=512$.
With longer windows, accuracy rises to 39.24 at $W=16\mathrm{K}$
and 38.86 at $W=32\mathrm{K}$.
Thus, even with the same set of documents, retrieval performance varies substantially with the calibration-window length.
In contrast, perplexity in Figure~\ref{fig:window}(b) remains
nearly unchanged at 18.72--18.88 for $W\geq1\mathrm{K}$.
Zero-shot accuracy likewise stays between 57.75 and 58.48 across all window lengths.
Calibration-window bias is therefore stronger at shorter windows,
and its effects appear primarily in retrieval performance.

\paragraph{Effect of window correction.}
Corrected Fisher achieves an average retrieval accuracy of 38.57
even at $W=512$, close to the 38.86 of Fisher with a 32K-token window,
and remains within 38.57--39.25 across all window lengths.
The correction therefore substantially reduces the dependence
of retrieval performance on window length.
As the window grows, the correction factor approaches 1
and the gap between the two methods narrows:
for $W\geq16\mathrm{K}$, their average retrieval accuracies
differ by at most 0.1 points.
Perplexity is similar before and after correction at most window lengths,
while at $W=512$, the correction reduces it from 19.72 to 19.01.

\begin{figure*}[t]
\centering

\includegraphics[width=1.\linewidth]{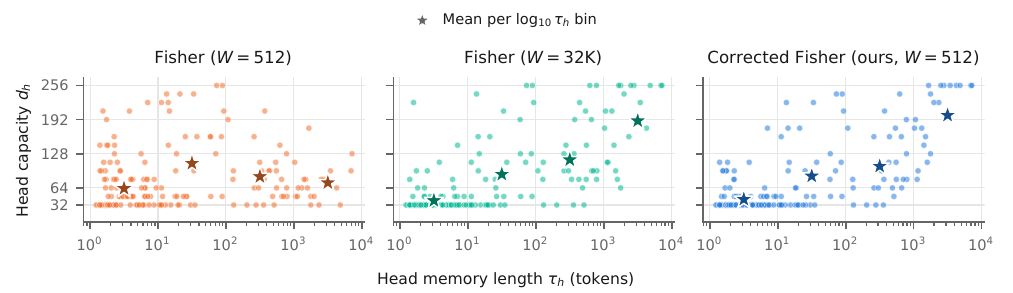}

\caption{Per-head capacity allocation at $\rho = 30\%$.
Each point is a head, plotted by its memory length $\tau_h$ and capacity $d_h$, and stars mark the mean capacity within each decade of $\tau_h$.
All allocations use the same documents as Figure~\ref{fig:window}.}
\label{fig:capacity}

\label{fig:memory_capacity}
\end{figure*}

\paragraph{Per-head capacity allocation.}
Figure~\ref{fig:capacity} shows the per-head capacity allocations
underlying these performance differences.
Compared with Fisher using a 32K-token window,
Fisher at $W=512$ assigns lower average capacities
to bins with $\tau_h\geq10^2$ and higher average capacities
to bins with $\tau_h<10^2$.
This is consistent with the truncation model:
short windows omit contributions from long-memory heads
beyond the window, underestimating their importance.
Applying the correction at the same $W=512$ allocates more capacity
to bins with $\tau_h\geq10^2$, bringing the mean capacities
across bins closer to those of Fisher with a 32K-token window.
Because the correction factor is shared by all channels within a head,
Fisher and Corrected Fisher have identical intra-head channel rankings
at the same window length and differ only in allocation across heads.
The retrieval gains from correction in Figure~\ref{fig:window}
therefore result from correcting the capacity allocation,
which suggests that retrieval performance depends strongly
on the capacity of long-memory heads.

\subsection{Analysis and ablations}
\label{sec:analysis}

\begin{table}[t]
\centering

\caption{
Ablation of allocation and channel selection on GDN.
Within each keep ratio $\rho$, successive rows differ only in allocation or channel selection.
Bold marks the best result for each retrieval metric and $\rho$.
}
\label{tab:ladder}

\normalsize
\setlength{\tabcolsep}{4pt}
\begin{tabular}{lllccccc}
\toprule
& & & \multicolumn{3}{c}{Retrieval tasks $\uparrow$} & \multicolumn{2}{c}{General language tasks} \\
\cmidrule(lr){4-6}\cmidrule(lr){7-8}
$\rho$ & Allocation & Selection & FDA & SWDE & Avg. & PPL$_{2\mathrm{K}}\downarrow$ & 0-shot$\uparrow$ \\
\midrule
-- & Dense & -- & 39.78 & 33.46 & 37.54 & 16.83 & 60.32 \\
\midrule
\multirow{8}{*}{30\%}
& Uniform (DRRQR) & RRQR & 8.99 & 9.28 & 20.06 & 20.53 & 55.09 \\
& RRQR energy & RRQR & 2.18 & 6.65 & 15.50 & 23.82 & 52.10 \\
& RRQR energy $\times\,\tau$ & RRQR & 25.98 & 28.12 & 32.19 & 23.34 & 53.85 \\
& State energy $\times\,\tau$ & RRQR & 27.52 & 30.27 & 33.04 & 24.11 & 53.35 \\
& Fisher & RRQR & 20.44 & 21.09 & 29.41 & 19.29 & 57.23 \\
& Fisher & Fisher & 22.52 & 28.40 & 33.80 & 18.88 & 58.35 \\
& Fisher $\times\,\tau$ & Fisher & 28.97 & 30.08 & 34.97 & 21.33 & 55.85 \\
& Corrected Fisher (ours) & Fisher & \textbf{36.24} & \textbf{37.30} & \textbf{38.88} & 18.95 & 58.01 \\
\midrule
\multirow{8}{*}{40\%}
& Uniform (DRRQR) & RRQR & 13.90 & 16.68 & 24.90 & 18.70 & 56.84 \\
& RRQR energy & RRQR & 4.54 & 8.81 & 16.67 & 22.34 & 53.19 \\
& RRQR energy $\times\,\tau$ & RRQR & 25.98 & 28.58 & 33.08 & 20.46 & 57.02 \\
& State energy $\times\,\tau$ & RRQR & 26.70 & 28.30 & 33.46 & 20.65 & 56.60 \\
& Fisher & RRQR & 31.79 & 31.30 & 33.70 & 18.15 & 58.01 \\
& Fisher & Fisher & 36.15 & 35.71 & 37.76 & 17.93 & 59.24 \\
& Fisher $\times\,\tau$ & Fisher & 30.06 & 30.93 & 36.33 & 19.69 & 57.11 \\
& Corrected Fisher (ours) & Fisher & \textbf{39.87} & \textbf{35.90} & \textbf{38.86} & 17.92 & 59.19 \\
\midrule
\multirow{8}{*}{50\%}
& Uniform (DRRQR) & RRQR & 20.07 & 19.31 & 27.20 & 18.11 & 57.46 \\
& RRQR energy & RRQR & 4.45 & 10.22 & 17.32 & 21.44 & 53.97 \\
& RRQR energy $\times\,\tau$ & RRQR & 31.97 & 30.18 & 35.55 & 19.32 & 58.48 \\
& State energy $\times\,\tau$ & RRQR & 30.97 & 30.93 & 35.98 & 19.36 & 58.22 \\
& Fisher & RRQR & 34.51 & 33.83 & 35.10 & 17.68 & 59.23 \\
& Fisher & Fisher & 38.60 & \textbf{36.55} & 37.83 & 17.47 & 59.80 \\
& Fisher $\times\,\tau$ & Fisher & 29.52 & 32.24 & 36.09 & 18.68 & 58.48 \\
& Corrected Fisher (ours) & Fisher & \textbf{39.60} & 36.18 & \textbf{38.25} & 17.46 & 59.67 \\
\bottomrule
\end{tabular}
\end{table}

Table~\ref{tab:ladder} shows the contribution of each component
by changing either allocation or channel selection at each step,
from uniform allocation to our method.

\paragraph{Allocation versus selection.}
With RRQR selection fixed, replacing uniform allocation
with Fisher-based allocation improves average retrieval accuracy
by 9.35, 8.80, and 7.90 points at keep ratios of 30\%, 40\%, and 50\%,
respectively.
With Fisher-based allocation fixed, replacing RRQR selection
with Fisher selection provides further gains of 4.39, 4.06,
and 2.73 points.
Thus, although Fisher-based channel selection also contributes,
per-head allocation accounts for 68--74\% of the retrieval
improvement from DRRQR to Fisher.

\paragraph{Local error and memory length.}
The effectiveness of per-head allocation depends on the allocation
criterion.
Allocation based on RRQR energy yields lower retrieval performance
than uniform allocation at all three budgets
(e.g., average retrieval accuracy of 15.50 versus 20.06
at a 30\% keep ratio).
This is because heads with longer memory lengths tend to have lower-rank key activations, so channels in these heads are pruned first when only local error (RRQR energy) is considered.
At 30\%, RRQR energy allocation retains only 592 channels
across the 10 heads with the longest memory lengths,
an average of 59 channels per head,
below the overall average capacity of 77.
Weighting RRQR energy by memory length (RRQR energy $\times\,\tau$)
retains all 2,560 channels in these heads and improves average
retrieval accuracy by 16.69, 16.41, and 18.23 points
at the three budgets, respectively, surpassing uniform allocation.
Using state energy instead of RRQR energy as the local error measure
further improves average retrieval accuracy by 0.4--0.9 points.
These results show that allocation based on local error
must also account for how long the error persists.

\paragraph{Local error versus Fisher importance.}
However, allocation based on memory-length-weighted local error
substantially degrades performance on general language tasks.
With the same RRQR selection, replacing State energy $\times\,\tau$
with Fisher-based allocation improves performance on general
language tasks at all three budgets; at 30\%, perplexity recovers from 24.11 to 19.29 and zero-shot accuracy from 53.35 to 57.23.
Retrieval performance, in contrast, depends on the budget.
At 40\%, Fisher-based allocation achieves higher scores on all retrieval metrics; at 50\%, it also achieves higher FDA and SWDE accuracy but a 0.88-point lower average retrieval accuracy; and at 30\%, its average retrieval accuracy is 3.63 points lower.
Thus, Fisher importance, which accounts for the effects on predictions,
helps preserve performance on general language tasks,
but importance measured within a 2K-token calibration window
does not adequately protect retrieval performance under tight budgets.
This is consistent with the calibration-window bias
discussed in Section~\ref{sec:window}.

\paragraph{Memory-length weighting versus window correction.}
Local error measures the error at a single step,
so weighting it by memory length can approximate
its cumulative effect over time.
Since Fisher importance already includes the effects observed within the window, multiplying it by $\tau_h$ places excessive weight on long-memory heads.
This produces mixed results across budgets.
At 30\%, Fisher $\times\,\tau$ improves FDA accuracy
from 22.52 to 28.97 relative to Fisher,
but worsens perplexity from 18.88 to 21.33.
At 40\% and 50\%, FDA accuracy drops by 6.09 and 9.08 points,
respectively, while average retrieval accuracy
and performance on general language tasks also decline.
Window correction instead compensates only for contributions
truncated beyond the window.
Corrected Fisher outperforms Fisher $\times\,\tau$
on both retrieval and general language tasks at all three budgets.

\subsection{Extension to a hybrid model}
\label{sec:hybrid}

\begin{table}[t]
\centering

\caption{
Results on Qwen3.5-2B-Base at $\rho = 50\%$.
All methods are training-free and prune only the GDN layers.
Calibration uses $W$-token prefixes of the same 128 documents,
with $W=2\mathrm{K}$ unless otherwise specified.
Bold marks the best result for each retrieval metric
among the 2K-calibrated methods.}
\label{tab:qwen}

\normalsize
\begin{tabular}{lcccccc}
\toprule
& \multicolumn{4}{c}{Retrieval tasks $\uparrow$}
& \multicolumn{2}{c}{General language tasks} \\
\cmidrule(lr){2-5}\cmidrule(lr){6-7}
Method & FDA & SWDE & Avg. & RULER$_{16\mathrm{K}}$
& PPL$_{2\mathrm{K}}\downarrow$ & 0-shot$\uparrow$ \\
\midrule
Dense
& 79.84 & 62.98 & 57.91 & 85.97 & 14.40 & 64.96 \\
\midrule
Fisher
& 71.03 & \textbf{66.45} & 57.67 & 63.32 & 16.11 & 64.87 \\
Corrected Fisher (ours)
& \textbf{73.84} & 65.32 & \textbf{58.63} & \textbf{67.56} & 16.02 & 64.56 \\
\arrayrulecolor{black!40}\cmidrule(lr){1-7}\arrayrulecolor{black}
Fisher ($W{=}32\mathrm{K}$)
& 76.48 & 65.98 & 58.19 & 66.98 & 16.04 & 64.72 \\
\bottomrule
\end{tabular}

\end{table}

\paragraph{Setup.}
To examine whether our method also applies to hybrid models, we evaluate it on Qwen3.5-2B-Base \citep{qwen}\footnote{\url{https://huggingface.co/Qwen/Qwen3.5-2B-Base}}.
The model consists of 18 GDN layers and 6 gated attention layers,
and we prune only the GDN layers.
Each GDN layer has 16 heads with $d_k=128$,
and we allocate capacity in blocks of $s=8$ channels at $\rho=50\%$.
For calibration, we use 128 documents from FineWeb-Edu containing at least 32,768 tokens, and $W$-token calibration uses the first $W$ tokens of each document.
Thus, the 2K and 32K calibrations use the same document set
and differ only in window length.
We evaluate RULER with a 16K-token context length and report its average score as RULER$_{16\mathrm{K}}$.

\paragraph{Effect of the calibration window.}
In Table~\ref{tab:qwen}, increasing the calibration window
from 2K to 32K improves Fisher's FDA accuracy from 71.03 to 76.48
and its RULER$_{16\mathrm{K}}$ score from 63.32 to 66.98.
In contrast, perplexity changes by only 0.07 and zero-shot accuracy
by only 0.15 points.
These results show that calibration-window length also affects
retrieval performance in a hybrid model, while its effects
are much less apparent in perplexity and zero-shot accuracy.

\paragraph{Effect of window correction.}
With the same 2K calibration window, Corrected Fisher improves
FDA accuracy by 2.81 points, average retrieval accuracy by 0.96 points,
and RULER$_{16\mathrm{K}}$ by 4.24 points over Fisher.
After correction, average retrieval accuracy and
RULER$_{16\mathrm{K}}$ reach 58.63 and 67.56, respectively,
comparable to the 58.19 and 66.98 of Fisher with a 32K-token window.
The correction changes perplexity by only 0.09 and zero-shot accuracy by 0.31 points.
Thus, at $\rho=50\%$, our correction also improves retrieval performance
in a hybrid model with a short calibration window,
while leaving perplexity and zero-shot accuracy nearly unchanged.

\subsection{Inference efficiency}
\label{sec:efficiency}

\begin{table}[t]
\centering

\caption{End-to-end decoding speedup of GDN pruned with Corrected Fisher relative to the dense model, with 1,024-token prompts and CUDA graphs. $\dagger$ indicates that the configuration runs, but speedup cannot be computed because the dense baseline is out of memory (OOM).}
\label{tab:efficiency}

\normalsize
\begin{tabular}{llcccccc}
\toprule
& & \multicolumn{6}{c}{Decode speedup at batch size} \\
\cmidrule(lr){3-8}
GPU & Model & 32 & 64 & 128 & 256 & 512 & 1024 \\
\midrule
\multirow{3}{*}{A5000}
& Dense & 1.00$\times$ & 1.00$\times$ & 1.00$\times$ & 1.00$\times$ & OOM & OOM \\
& $\rho = 30\%$ & 1.53$\times$ & 1.81$\times$ & 1.99$\times$ & 2.19$\times$ & $\dagger$ & $\dagger$ \\
& $\rho = 50\%$ & 1.33$\times$ & 1.47$\times$ & 1.56$\times$ & 1.65$\times$ & $\dagger$ & OOM \\
\midrule
\multirow{3}{*}{A100}
& Dense & 1.00$\times$ & 1.00$\times$ & 1.00$\times$ & 1.00$\times$ & 1.00$\times$ & 1.00$\times$ \\
& $\rho = 30\%$ & 1.33$\times$ & 1.54$\times$ & 1.81$\times$ & 2.03$\times$ & 2.14$\times$ & 2.19$\times$ \\
& $\rho = 50\%$ & 1.22$\times$ & 1.35$\times$ & 1.48$\times$ & 1.58$\times$ & 1.63$\times$ & 1.66$\times$ \\
\bottomrule
\end{tabular}

\end{table}

Removing channels reduces the size of the recurrent state by the same ratio.
To support different recurrent state sizes across heads during decoding,
we implement a decode kernel that processes heads of different capacities
in a single kernel launch.
Table~\ref{tab:efficiency} compares the decoding speed of GDN
pruned with Corrected Fisher against the dense model
on the same GPU at the same batch size.

\paragraph{Decoding speedup.}
On both GPUs, smaller keep ratios yield faster decoding,
and speedup increases with batch size.
At a batch size of 256, $\rho=30\%$ achieves speedups of
$2.19\times$ and $2.03\times$ on the A5000 and A100, respectively,
while $\rho=50\%$ achieves $1.65\times$ and $1.58\times$.
Increasing the batch size to 1,024 on the A100 raises these speedups to $2.19\times$ and $1.66\times$.
This is because each decoding step must read a separate state
for every sequence in the batch.
As batch size increases, the cost of accessing these states
therefore becomes larger relative to that of reading model weights,
which are shared across sequences.
On the A100 at a batch size of 256, the state update kernel alone
achieves speedups of $2.84\times$ and $1.88\times$
for $\rho=30\%$ and $50\%$, respectively,
approaching the state compression factor $1/\rho$.
Thus, reduced state size translates into actual decoding speedups
even when heads have different capacities,
and the decoding throughput is within 1.5\% of that of uniform pruning
at the same $\rho$ on the A5000 and within 7\% on the A100.

\paragraph{Memory and batch size.}
Pruning also expands the range of feasible batch sizes.
On the A5000, the maximum batch size is 384 for the dense model, compared with 1,280 and 768 for $\rho = 30\%$ and $50\%$; on the A100, it is 1,536 for the dense model and 4,096 and 3,072 for $\rho = 30\%$ and $50\%$.
Consequently, on the A5000, the dense model runs out of memory at batch sizes of 512 and 1,024 in Table~\ref{tab:efficiency}, whereas $\rho = 30\%$ runs at both batch sizes and $\rho = 50\%$ runs at 512.

\section{Discussion}
\label{sec:discussion}

\paragraph{Calibration-window bias beyond pruning.}

To examine whether calibration-window bias also occurs in other
state compression methods, we apply the same analysis to
GGA~\citep{huang2026lowbit}, which uses gradient-based importance
to allocate quantization precision across heads.
Whereas \citet{huang2026lowbit} evaluate GGA on hybrid models,
we evaluate it on GDN 1.3B, the pure linear attention model used
in our experiments, using the GGA implementation in StateQuant~\citep{haller2026statequant}.
We compute bit allocations for a 4-bit configuration using
the first 2K or 32K tokens of the same 32 documents from FineWeb-Edu,
keeping 32 heads in FP16 in both settings.
We quantize the states at every token during both prefill and decoding.

\paragraph{Effect of the calibration window.}

In Table~\ref{tab:gga}, increasing the calibration window
from 2K to 32K improves average retrieval accuracy from 35.22 to 37.64
and RULER$_{2\mathrm{K}}$ from 41.59 to 45.82.
The bit allocation shifts toward long-memory heads:
the share of total bits assigned to the 44 heads with the longest
memory lengths increases from 36.5\% to 50.0\%,
and the median memory length of heads retained in FP16
increases from 20 to 1,094 tokens.
In contrast, perplexity improves only slightly, from 17.12 to 16.94,
and zero-shot accuracy is 60.06 in both settings.
Thus, even with the same documents and storage budget,
calibration-window length changes both bit allocation
and retrieval performance, while these differences are much less
apparent in general language tasks.
This mirrors the calibration-window bias observed in pruning.

\paragraph{Window correction for quantization.}

GGA constructs its cost by weighting squared quantization residuals
with squared adjoints and summing over positions.
At each state position, the adjoint accumulates gradient contributions
from subsequent losses.
When these gradient contributions to the same state error accumulate
in the same direction, their positive cross terms also contribute
to the cost.
In this case, omitting contributions beyond the window can have
a larger effect than predicted by the truncation model in
Section~\ref{sec:window_correction}, which neglects cross terms.
To reflect this possibility, we consider $c(\tau_h,W)^2$,
obtained by squaring the correction factor $c(\tau_h,W)$
for the unsquared decay $e^{-\Delta/\tau_h}$
($\lambda=\tau_h$ in Eq.~\eqref{eq:window_correction}).
We compare this squared correction with $c(\tau_h/2,W)$,
the correction used for Fisher importance.

Applying the correction $c(\tau_h/2,W)$ to importance
measured with 2K-token calibration improves average retrieval accuracy
to 36.10, but leaves RULER$_{2\mathrm{K}}$ nearly unchanged.
In contrast, applying $c(\tau_h,W)^2$ raises the average retrieval accuracy to 36.63, narrowing the gap to the 32K calibration, and RULER$_{2\mathrm{K}}$ reaches 45.78, nearly matching the 32K result of 45.82.
Perplexity and zero-shot accuracy remain nearly unchanged
at 17.05 and 60.11, respectively.
These results suggest that allocating state capacity or precision
based on importance measured during calibration should account for
the relationship between calibration-window length
and head memory length.

\begin{table}[t]
\centering

\caption{
Calibration-window bias in gradient-based state quantization (GGA, 4-bit) on GDN.
Bit allocations are computed from the first 2K or 32K tokens of the same 32 documents, with the same total bits and 32 heads kept in FP16.
States are quantized at every token, including the prompt.
The 32K result is a reference with a longer calibration window.
}
\label{tab:gga}

\normalsize
\setlength{\tabcolsep}{4pt}
\begin{tabular}{llcccc}
\toprule
& & \multicolumn{2}{c}{Retrieval tasks $\uparrow$} & \multicolumn{2}{c}{General language tasks} \\
\cmidrule(lr){3-4}\cmidrule(lr){5-6}
Window & Correction & Avg. & RULER$_{2\mathrm{K}}$ & PPL$_{2\mathrm{K}}\downarrow$ & 0-shot$\uparrow$ \\
\midrule
\multicolumn{2}{l}{Dense} & 37.54 & 47.10 & 16.83 & 60.32 \\
\midrule
2K & -- & 35.22 & 41.59 & 17.12 & 60.06 \\
2K & $c(\tau_h/2, W)$ & 36.10 & 41.65 & 17.12 & 59.79 \\
2K & $c(\tau_h, W)^2$ & 36.63 & 45.78 & 17.05 & 60.11 \\
\arrayrulecolor{black!40}\cmidrule(lr){1-6}\arrayrulecolor{black}
32K & -- & 37.64 & 45.82 & 16.94 & 60.06 \\
\bottomrule
\end{tabular}
\end{table}

\section{Conclusion}
\label{sec:conclusion}

We show that per-head capacity allocation substantially affects model quality after channel pruning for linear attention recurrent states.
In particular, Fisher importance measured within a finite calibration
window exhibits a calibration-window bias: it underestimates the relative
importance of heads whose memory lengths are long compared with the window.
This bias manifests in retrieval performance while remaining largely
invisible in perplexity and zero-shot accuracy.
To address this, we use per-head memory lengths and the calibration-window length to approximate the fraction of temporal contributions observed within the window, and propose a correction that adjusts relative importance across heads while preserving intra-head channel rankings.
On GDN, the proposed method achieves retrieval performance comparable to Fisher-based allocation with a 32K-token calibration window, using only a 2K-token window, without additional training.
At a keep ratio of 50\%, it outperforms DRRQR with recovery fine-tuning across all retrieval metrics, perplexity, and zero-shot accuracy.
We also implement a decode kernel that supports heads with different capacities, translating the reduced state size into a $2.03\times$ end-to-end decoding speedup over the dense model on an A100 GPU at a 30\% keep ratio and a batch size of 256.
The observation of the same calibration-window bias in state quantization suggests that allocating recurrent-state capacity or precision based on importance measured on calibration data should account for the relationship between the calibration-window length and the memory length.

\bibliographystyle{unsrtnat}
\bibliography{references}

\end{document}